%% file: main.tex
\documentclass[10pt,twocolumn,letterpaper]{article}

\usepackage[pagenumbers]{cvpr}

\input{preamble}

\definecolor{cvprblue}{rgb}{0.21,0.49,0.74}
\usepackage[pagebackref,breaklinks,colorlinks,allcolors=cvprblue]{hyperref}
\usepackage[capitalize]{cleveref}   %

\def\confName{CVPR}
\def\confYear{2027}

\title{SDFleap: Neural SDF Just Needs a Good Start}

\author{\begin{tabular}[t]{@{}c@{}}
Ilia Chelak$^{1,2}$\qquad Yoichi Sato$^{1}$\qquad Yasuyuki Matsushita$^{2}$\\
{\normalsize $^{1}$The University of Tokyo\qquad $^{2}$Microsoft Research Asia}\\
{\small\url{https://ilia-chelak.github.io/SDFleap/}}
\end{tabular}}

\begin{document}

\makeatletter
\g@addto@macro\@maketitle{\input{fig/teaser}}
\makeatother

\maketitle
\input{sec/0_abstract}
\input{sec/1_intro}
\input{sec/2_related}
\input{sec/3_method}
\input{sec/4_experiments}
\input{sec/5_conclusion}

{
    \small
    \bibliographystyle{ieeenat_fullname}
    \bibliography{main}
}

\appendix
\hyphenation{SDFleap}
\setcounter{figure}{0}
\setcounter{table}{0}
\renewcommand{\theHfigure}{S\arabic{figure}}
\renewcommand{\theHtable}{S\arabic{table}}
\input{sec/supplement}

\end{document}

%% file: preamble.tex
\usepackage[T1]{fontenc}
\usepackage{graphicx}
\usepackage{amsmath}
\usepackage{amssymb}
\usepackage{mathtools}
\usepackage{bm}
\usepackage{booktabs}
\usepackage{multirow}
\usepackage{subcaption}
\usepackage{xcolor}
\usepackage{colortbl}
\usepackage{microtype}
\usepackage{adjustbox}

\newcommand{\ours}{SDFleap\xspace}
\newcommand{\x}{\mathbf{x}}
\newcommand{\rr}{\mathbf{r}}
\newcommand{\cc}{\mathbf{c}}
\newcommand{\R}{\mathbb{R}}
\newcommand{\sdf}{f_{\theta}}

\newcommand{\best}[1]{\textbf{#1}}
\newcommand{\second}[1]{\underline{#1}}

%% file: fig/teaser.tex
\begin{center}
  \begin{minipage}{\textwidth}
    \centering
    \includegraphics[width=\linewidth]{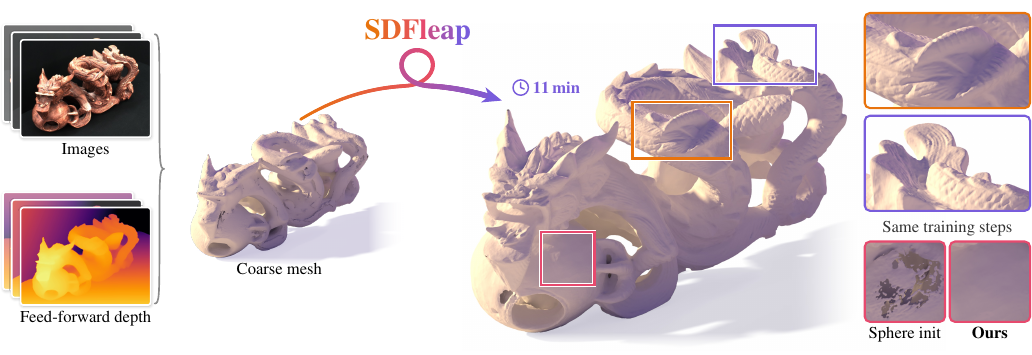}
    \captionof{figure}{\textbf{Detailed surface in minutes.} SDFleap pretrains the neural SDF on a watertight mesh built from feedforward depth maps, then trains on the images and reaches fine relief after $11$ minutes of training (right). Started from a sphere instead, the same training leaves holes in the dragon's surface after the same number of steps (bottom, rose box on our mesh).}
    \label{fig:teaser}
  \end{minipage}
\end{center}
\vspace{4pt}

%% file: sec/0_abstract.tex
\begin{abstract}
Sharp neural surface reconstruction need not require hours of optimization. We present SDFleap, which reconstructs detailed surfaces in minutes by separating coarse shape acquisition from photometric refinement. Rather than learning global shape from a generic initialization, we initialize a neural signed distance field (SDF) from coarse geometry predicted by a feedforward geometry model. However, directly fitting an SDF to depth-derived points can leave spurious surfaces and floaters. We instead fuse the predicted depths and carve observed free space to construct a watertight mesh, which provides a consistent inside--outside structure for SDF pretraining. On ten Skoltech3D objects with sharp surface detail, our method achieves a mean F1-score of 74.4\%, outperforming Gaussian Wrapping and PGSR by 10.1 and 14.0 points, respectively.
\end{abstract}

%% file: sec/1_intro.tex
\section{Introduction}
\label{sec:intro}

Recovering fine surface detail from multi-view images is essential for 3D computer vision. Neural signed distance function (SDF) methods~\cite{wang2021neus, yariv2021volsdf, li2023neuralangelo} represent surfaces implicitly and can capture intricate surface detail at the cost of lengthy per-scene optimization. Gaussian Splatting (GS) methods~\cite{huang20242dgs, yu2024gof, chen2025pgsr, gomez2026gaussianwrapping} offer a faster alternative, reconstructing surfaces in minutes, although the regularization used to enforce geometric consistency often smooths fine detail. More recently, feedforward geometry models (FGMs)~\cite{wang2024dust3r, wang2025vggt, lin2026da3} take speed further by predicting scene geometry directly from images in seconds, while their predictions today are limited to coarse structure. We want a method that is both fast and geometrically accurate, recovering fine detail within minutes.

\begin{figure}
    \centering
    \includegraphics[width=1\linewidth]{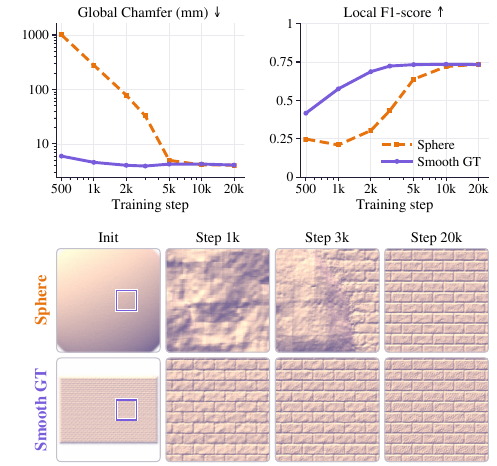}
    \caption{
    \textbf{Coarse initialization accelerates fine-detail recovery.} We compare sphere initialization with initialization from a smoothed ground truth (Smooth GT) on a synthetic scene. Top: global shape accuracy with Chamfer distance ($\downarrow$, mm) and local fine-detail accuracy F1-score ($\uparrow$, \%) over training steps. Bottom: initial geometry and surface crops at selected steps; the regions with violet boxes are magnified. Smooth GT initialization reaches comparable final accuracy in fewer steps than sphere initialization.
    }
    \label{fig:sdf_global}
\end{figure}

To achieve both speed and accuracy, we revisit the initialization of neural SDF methods. Starting from a generic shape requires photometric optimization to recover both global shape and fine detail. In the controlled experiment of Fig.~\ref{fig:sdf_global}, a sphere-initialized SDF spends most of its optimization budget acquiring the global shape, and fine details emerge only later. When initialized from smoothed ground-truth geometry, the same neural SDF model reaches comparable final geometric quality several times faster, even though the initialization contains no fine detail. Our key finding is that coarse geometry initialization reduces the optimization spent on global shape acquisition, leaving more of the available computation budget for fine-detail recovery.

Building upon this finding, we introduce \ours{}, which initializes a neural SDF from coarse FGM geometry before photometric refinement (Fig.~\ref{fig:teaser}). We find that fitting the SDF directly to depth-derived points can produce spurious surfaces and floaters that persist during refinement, as these points do not fully constrain the SDF away from the observations. Our method instead constructs a \emph{watertight} mesh that provides consistent inside--outside supervision and pretrains the neural SDF on the mesh. The watertight mesh guides only pretraining, leaving subsequent photometric refinement free to correct the coarse shape and recover fine detail without a persistent geometric constraint.

With this initialization, \ours{} reconstructs detailed surfaces in minutes. On ten Skoltech3D objects~\cite{voynov2023skoltech3d} with sharp surface detail, it achieves a mean F1-score of $74.4\%$, exceeding Gaussian Wrapping~\cite{gomez2026gaussianwrapping} and PGSR~\cite{chen2025pgsr} by $10.1$ and $14.0$ percentage points, respectively, with a mean training time of $12$ minutes. On the eight NeRF Synthetic scenes~\cite{mildenhall2021nerf}, it also achieves the lowest mean Chamfer distance among the evaluated methods. These results demonstrate a favorable accuracy--time tradeoff for neural SDF reconstruction.

Our chief contributions are:
\begin{itemize}
\item We show that coarse geometry initialization reduces the optimization effort spent on global shape acquisition, making more of the computation budget available for fine-detail recovery that leads to fast convergence.
\item We present a watertight initialization pipeline that converts FGM depth predictions into consistent signed-distance supervision for neural SDF pretraining.
\item We show that \ours{} reconstructs detailed surfaces in minutes, improving geometric accuracy over the evaluated GS baselines on Skoltech3D and NeRF Synthetic.
\end{itemize}

%% file: sec/2_related.tex
\section{Related Work}
\label{sec:related}

Our goal is fine-detail surface reconstruction within minutes, with a focus on the role of coarse initialization. We therefore discuss prior work related to efficient reconstruction, geometric guidance, and geometry-aware initialization.

\paragraph{Efficient neural surface reconstruction.}
Neural Radiance Fields (NeRFs)~\cite{mildenhall2021nerf} reconstruct appearance through differentiable volume rendering~\cite{Kajiya1984VR, max1995optical}. Grid-based representations~\cite{fridovichkeil2022plenoxels, sun2022dvgo, chen2022tensorf, muller2022instant} and Gaussian Splatting~\cite{kerbl2023gaussian} substantially accelerate image fitting, although accurate appearance rendering alone does not ensure accurate geometric surfaces~\cite{oechsle2021unisurf, huang20242dgs}. Implicit neural methods, such as NeuS~\cite{wang2021neus} and VolSDF~\cite{yariv2021volsdf}, instead represent surfaces as the zero-level sets of SDFs and reconstruct an SDF via volume rendering. Objects as Volumes~\cite{miller2024oav} provides a stochastic geometry framework for rendering opaque surfaces. Neuralangelo~\cite{li2023neuralangelo} combines hash encoding with numerical derivatives and coarse-to-fine training to recover detailed surfaces, while NeuS2~\cite{wang2023neus2} and PermutoSDF~\cite{rosu2023permutosdf} accelerate neural SDF reconstruction through efficient representations.

Surface-oriented Gaussian-based methods, including 2DGS~\cite{huang20242dgs}, PGSR~\cite{chen2025pgsr}, and Gaussian Wrapping~\cite{gomez2026gaussianwrapping}, provide efficient alternatives, as do sparse-voxel approaches such as GeoSVR~\cite{li2025geosvr}. These methods address surface consistency via their representations, rendering formulations, and geometric regularization. Our method shares their goal of efficient reconstruction, with particular emphasis on fine surface detail. Beyond representational efficiency, we examine the effect of geometry initialization on the accuracy that can be achieved within a limited computation budget.

\paragraph{Feedforward geometry and geometric guidance.}
Feedforward geometry models, including DUSt3R~\cite{wang2024dust3r}, MASt3R~\cite{leroy2024mast3r}, VGGT~\cite{wang2025vggt}, and Depth Anything 3~\cite{lin2026da3}, predict geometric quantities such as point maps, depth, and camera parameters directly from images. They produce scene geometry without lengthy per-scene optimization, although they are still unable to recover fine surface detail. FINS~\cite{chu2025fins} also leverages feedforward-model geometry to construct neural SDF representations from a single image or a small number of images. Our focus is the accuracy--time tradeoff of fine-detail reconstruction from multiple views, rather than the single- or sparse-view SDF reconstruction setting emphasized by FINS.

Geometric observations can also supervise reconstruction via optimization. GeoNeuS~\cite{fu2022geoneus} uses sparse structure-from-motion points, while MonoSDF~\cite{yu2022monosdf} incorporates monocular depth and normal cues as priors during optimization. Unlike these methods, we study the benefit of a better initialization rather than continued depth guidance.

\paragraph{Geometry-aware initialization.}
Geometric network initialization~\cite{atzmon2020sal} provides a generic starting shape, while meta-learning methods~\cite{tancik2021learned, sitzmann2020metasdf} learn initial parameters across tasks or shapes. Scene-specific initialization has also been explored for Gaussian Splatting using feedforward point maps~\cite{fan2024instantsplat} and dense correspondence-derived points~\cite{kotovenko2026edgs}. For neural surfaces, ViiNeuS~\cite{djeghim2025viineus} progressively transitions from a volumetric density representation to an SDF to initialize urban-scene reconstruction. PR-NeuS~\cite{xu2023prneus} fuses predicted local SDFs into a coarse global basis and learns a hash-encoded residual with prior-guided sampling. These methods establish the value of geometry-aware starting points for neural reconstruction.

Building on these findings, we develop SDFleap, a neural surface reconstruction method for recovering fine detail within minutes. Our emphasis is on whether a better starting shape reduces the cost of global shape acquisition and leaves more of the available budget for fine-detail recovery.

%% file: sec/3_method.tex
\section{Method}
\label{sec:method}

We present \ours{}, a neural SDF (Sec.~\ref{sec:preliminaries}) method that reconstructs sharp surfaces from multi-view images with a runtime comparable to that of Gaussian Splatting. Its central component is a watertight initialization extracted from FGM depth maps (Sec.~\ref{sec:init}), on which the model is pretrained (Sec.~\ref{sec:pretrain}) before photometric optimization (Sec.~\ref{sec:optimization}).

\subsection{Preliminaries}
\label{sec:preliminaries}

We represent scene geometry with a neural signed distance function (SDF) $f$. It maps each 3D position to the distance from the closest surface point, with positive values outside and negative values inside. The surface is its zero-level set,
\begin{equation}
    S = \{\x \in \R^3 \mid f(\x) = 0\}.
\end{equation}

A color field maps a spatial position and viewing direction to RGB color. To render a pixel, we cast a camera ray $\rr$ and divide it into $N$ sampled intervals. Each interval has a color $\cc_i$ and an opacity $\alpha_i$ derived from the SDF using the Objects as Volumes (OaV) formulation~\cite{miller2024oav}. We composite these quantities with volume rendering~\cite{Kajiya1984VR, max1995optical},
\begin{equation}
    \hat{\mathbf{C}}(\rr) = \sum_{i=1}^N T_i \alpha_i \cc_i,
    \qquad T_i = \prod_{j=1}^{i-1}\left(1 - \alpha_j\right),
    \label{eq:vr}
\end{equation}
where $T_i$ is the fraction of light transmitted through the preceding intervals. This differentiable rendering connects the scene geometry and color field to the observed images.

We then supervise rendered colors with an $\ell_1$ photometric loss over a batch of camera rays $\mathcal{R}$,
\begin{equation}
    \mathcal{L}_{\text{photo}} = \frac{1}{|\mathcal{R}|} \sum_{\rr \in \mathcal{R}} \big\|\hat{\mathbf{C}}(\rr) - \mathbf{C}(\rr)\big\|_1,
    \label{eq:photo}
\end{equation}
where $\mathbf{C}$ denotes the observed RGB colors.

\subsection{Watertight geometry initialization}
\label{sec:init}
\label{sec:mesh_extract}

Coarse geometry provides a useful starting point for neural SDF optimization only if it supports consistent signed-distance supervision. Depth-derived points from an FGM constrain the observed surface; however, they do not uniquely determine which regions of space lie inside or outside the object. Closing the surface with screened Poisson reconstruction~\cite{kazhdan2006poisson, kazhdan2013screened} resolves this ambiguity, yet can introduce large sheets in sparsely observed regions. Watertightness alone is therefore insufficient: surface completion must also respect the free-space evidence in the input views. We design an initialization method that fulfills these two requirements through a depth-derived envelope for enveloped Poisson reconstruction~\cite{kazhdan2020envelope}.

\paragraph{Surface and free-space constraints.} Each FGM depth map supplies two kinds of information that can be turned into constraints: (1) surface samples that locate the observed geometry, and (2) free-space evidence that restricts its completion. The surface samples form an oriented point cloud $\mathcal{P}$. Their normals are estimated from local depth neighborhoods and oriented toward the cameras, while samples with low confidence or at depth discontinuities are discarded. Transforming the remaining reliable points and normals into a common coordinate system provides the surface constraints for Poisson reconstruction.

\paragraph{Free-space-constrained completion.} A depth predicted by an FGM indicates empty space in front of the surface, whereas the region behind it remains unobserved rather than necessarily occupied. To combine this evidence across potentially inconsistent predictions, we use a coarse voxel grid that accumulates competing votes for free-space carving~\cite{curless1996volumetric, kutulakos2000theory}. For a voxel with depth $z_k$ in view $k$, let $D_k$ denote the predicted depth at its projection. The view casts free-space and behind-surface votes, $v_k^{\text{free}}$ and $v_k^{\text{back}}$, for carving or retaining the voxel,
\begin{equation}
\left\{
\begin{array}{lll}
        v_k^{\text{free}} &=& \mathbf{1}\left[z_k < D_k - m\right], \\
        v_k^{\text{back}} &=& \mathbf{1}\left[z_k > D_k + m\right].
\end{array}
\right.
    \label{eq:votes}
\end{equation}
Here, only valid projections with confidence-filtered depths contribute, and the margin $m$ leaves a narrow band around the predicted surface undecided. Summing these votes across views $\{k\}$ gives $n_{\text{free}} (=\Sigma_k v_k^{\text{free}})$ and $n_{\text{back}} (=\Sigma_k v_k^{\text{back}})$. Under our voting rule, a voxel is removed when
\begin{equation}
n_{\text{free}} > 0 \quad\text{and}\quad n_{\text{free}} \geq n_{\text{back}}.
\label{eq:carve}
\end{equation}
In this manner, the summed behind-surface votes $n_{\text{back}}$ counterbalance conflicting free-space predictions without asserting occupancy. Voxels with free-space evidence $n_{\text{free}} > 0$ remain available for surface completion. The supplementary material (Sec.~\ref{sec:supp_implementation}) describes the implementation details of these base rules.

We use the boundary of the uncarved volume as the envelope $\mathcal{E}$, with its normals oriented into free space. Enveloped Poisson reconstruction fits the oriented points $\mathcal{P}$ while the envelope restricts extensions into predicted empty space. After removing small components far from $\mathcal{P}$, the resulting watertight mesh $\mathcal{M}$ provides signed-distance targets for pretraining. Mesh supervision is removed during subsequent photometric refinement.

\begin{figure*}[t]
  \centering
  \includegraphics[width=\linewidth]{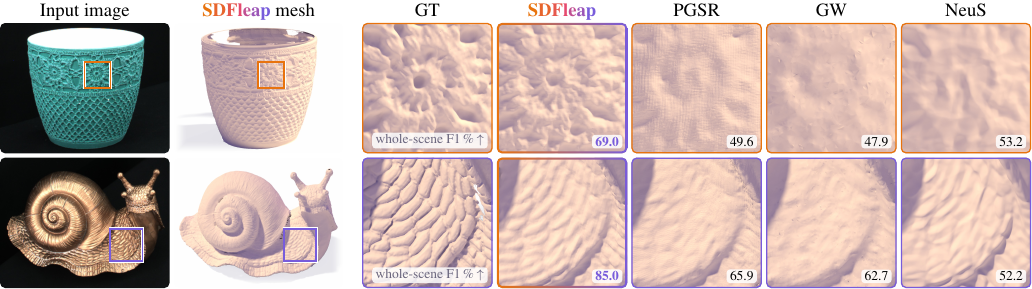}\par
  \vspace{2pt}
  \caption{\textbf{Qualitative comparison on Skoltech3D.} Carved pot (top) and Golden snail (bottom). Left: the input image and our mesh, with the zoomed region boxed. Right: the region on the reference scan (GT) and on each reconstruction. \ours{} recovers the rosette of the pot's ornament, which the baselines smooth out, and more of the scales on the snail's foot than PGSR and GW. Corner numbers are whole-scene F1-scores ($\uparrow$, \%) at a $0.5$\,mm  threshold, not scores for the displayed crops.}
  \label{fig:skoltech_res}
\end{figure*}

\begin{table*}[t]
  \centering
  \footnotesize
  \setlength{\tabcolsep}{3pt}
  \ifdefined\skcol\else\newlength{\skcol}\fi
  \settowidth{\skcol}{\begin{tabular}{@{}c@{}}Castle\\land\\Chicken\\toy\\Dragon\\Golden\\snail\\Carved\\pot\\Ribbed\\flowerpot\\Castle\\towers\\Starry\\jug\\Relief\\kettle\\Braided\\box\\Mean\end{tabular}}
  \begin{tabular*}{\textwidth}{l@{\hspace{6pt}}l@{\extracolsep{\fill}}*{11}{>{\centering\arraybackslash}p{\skcol}}c}
    \toprule
    \multicolumn{2}{l}{Method} & \begin{tabular}[b]{@{}c@{}}Castle\\land\end{tabular} & \begin{tabular}[b]{@{}c@{}}Chicken\\toy\end{tabular} & Dragon & \begin{tabular}[b]{@{}c@{}}Golden\\snail\end{tabular} & \begin{tabular}[b]{@{}c@{}}Carved\\pot\end{tabular} & \begin{tabular}[b]{@{}c@{}}Ribbed\\flowerpot\end{tabular} & \begin{tabular}[b]{@{}c@{}}Castle\\towers\end{tabular} & \begin{tabular}[b]{@{}c@{}}Starry\\jug\end{tabular} & \begin{tabular}[b]{@{}c@{}}Relief\\kettle\end{tabular} & \begin{tabular}[b]{@{}c@{}}Braided\\box\end{tabular} & Mean & Time \\
    \cmidrule(r){1-2}\cmidrule(lr){3-12}\cmidrule(lr){13-13}\cmidrule(l){14-14}
    \multirow{3}{*}{PGSR~\cite{chen2025pgsr}} & P & \second{48.8} & 39.6 & 64.3 & \second{59.4} & 47.2 & 69.2 & 41.1 & 61.0 & 48.0 & 67.5 & 54.6 & \multirow{3}{*}{22\,min} \\
     & R & 59.7 & \second{65.1} & 69.5 & \second{73.9} & 52.2 & \second{84.4} & 58.8 & \best{81.6} & 67.4 & 69.8 & 68.2 &  \\
     & F1 & 53.7 & \second{49.2} & 66.8 & \second{65.9} & 49.6 & \second{76.0} & 48.4 & 69.8 & 56.0 & 68.6 & 60.4 &  \\
    \midrule
    \multirow{3}{*}{GW~\cite{gomez2026gaussianwrapping}} & P & 48.1 & 38.3 & \second{70.3} & 57.2 & 45.7 & \best{73.4} & 41.5 & 57.8 & 66.6 & \second{83.3} & \second{58.2} & \multirow{3}{*}{\second{14}\,min} \\
     & R & \second{62.2} & 63.7 & \second{75.6} & 69.4 & 50.3 & \best{92.0} & \second{61.2} & 79.2 & \second{74.4} & \second{94.4} & \second{72.3} &  \\
     & F1 & \second{54.2} & 47.9 & \second{72.9} & 62.7 & 47.9 & \best{81.6} & \second{49.4} & 66.8 & 70.3 & \second{88.5} & \second{64.2} &  \\
    \midrule
    \multirow{3}{*}{NeuS~\cite{wang2021neus}} & P & 48.7 & \second{44.8} & 56.4 & 54.9 & \second{53.1} & 58.3 & \second{47.6} & \best{76.5} & \second{76.4} & 59.0 & 57.6 & \multirow{3}{*}{6\,h} \\
     & R & 46.3 & 44.9 & 53.1 & 49.7 & \second{53.3} & 62.6 & 48.7 & 76.6 & 68.7 & 62.0 & 56.6 &  \\
     & F1 & 47.5 & 44.9 & 54.7 & 52.2 & \second{53.2} & 60.4 & 48.2 & \best{76.6} & \second{72.3} & 60.5 & 57.0 &  \\
    \midrule
    \multirow{3}{*}{\ours{}} & P & \best{61.1} & \best{51.8} & \best{80.9} & \best{84.4} & \best{68.3} & \second{70.6} & \best{56.6} & \second{70.0} & \best{79.5} & \best{89.2} & \best{71.2} & \multirow{3}{*}{\best{12}\,min} \\
     & R & \best{67.6} & \best{67.7} & \best{79.2} & \best{85.5} & \best{69.8} & 78.3 & \best{65.4} & \second{79.6} & \best{88.2} & \best{98.6} & \best{78.0} &  \\
     & F1 & \best{64.2} & \best{58.7} & \best{80.0} & \best{85.0} & \best{69.0} & 74.2 & \best{60.7} & \second{74.5} & \best{83.6} & \best{93.7} & \best{74.4} &  \\
    \bottomrule
  \end{tabular*}
  \caption{\textbf{Geometry accuracy on Skoltech3D.} Precision (P), recall (R), and F1-score (F1) ($\uparrow$, \%, at $\tau = 0.5$\,mm). Best in \best{bold}, second best \second{underlined}. Time is the mean training time per scene on one RTX~5090. Most of the gain of \ours{} comes from higher precision.}
  \label{tab:skoltech}
\end{table*}

\begin{figure*}[t]
  \centering
  \includegraphics[width=\linewidth]{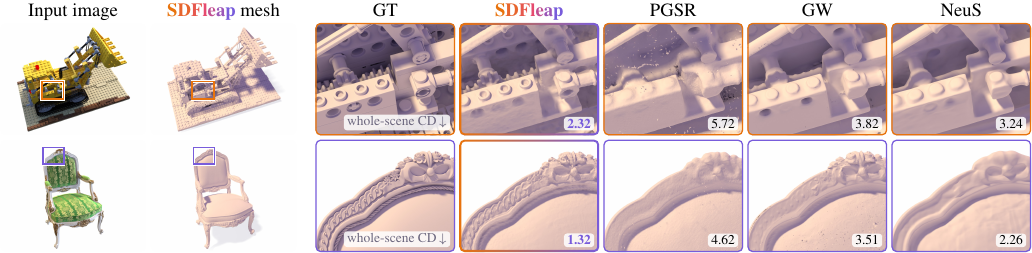}
  \caption{\textbf{Qualitative comparison on NeRF Synthetic.} Lego and Chair, arranged as in Fig.~\ref{fig:skoltech_res}. \ours{} recovers the gear teeth and beam holes of Lego and the braided carving on the chair's frame. Corner numbers are whole-scene Chamfer distances ($\downarrow$, $10^{-3}$ Blender units), not errors for the displayed crops.}
  \label{fig:nerf_synthetic}
  \par\vspace{8pt}
\begin{minipage}{\linewidth}
  \centering
  \footnotesize
  \captionsetup{type=table}
  \setlength{\tabcolsep}{3pt}
  \begin{tabular*}{\textwidth}{l@{\extracolsep{\fill}}*{10}{c}}
    \toprule
    Method & Chair & Drums & Ficus & Hotdog & Lego & Materials & Mic & Ship & Mean & Time \\
    \midrule
    PGSR~\cite{chen2025pgsr} & 4.62 & 7.94 & 6.27 & 6.19 & 5.72 & 18.4 & 7.24 & 17.0 & 9.18 & 10\,min \\
    GW~\cite{gomez2026gaussianwrapping} & 3.51 & 8.25 & \second{2.07} & 8.15 & 3.82 & \second{3.00} & \best{2.42} & 6.00 & 4.65 & \best{7}\,min \\
    NeuS~\cite{wang2021neus} & \second{2.26} & \second{7.23} & 11.1 & \best{3.15} & \second{3.24} & \best{1.30} & 2.93 & \second{2.74} & \second{4.24} & 4\,h \\
    \midrule
    \ours{} & \best{1.32} & \best{3.98} & \best{1.77} & \second{3.95} & \best{2.32} & 7.51 & \second{2.44} & \best{2.55} & \best{3.23} & \second{8}\,min \\
    \bottomrule
  \end{tabular*}
  \caption{\textbf{NeRF Synthetic Chamfer distance} ($\downarrow$, $10^{-3}$ Blender units). Time is the mean training time of RTX~5090 reference runs. Best in \best{bold}, second best \second{underlined}.}
  \label{tab:nerf_synthetic}
\end{minipage}
\end{figure*}

\subsection{Model pretraining}
\label{sec:pretrain}

We initialize the neural SDF $\sdf$ with trainable parameters $\theta$ by fitting it to the watertight mesh $\mathcal{M}$ of Sec.~\ref{sec:init}, following INGP~\cite{muller2022instant, takikawa2021nglod}. The mesh defines a target signed-distance function $f^*$. Its magnitude is the distance to the nearest point on the mesh, and its sign distinguishes the exterior from the interior using the angle-weighted pseudonormal at that point~\cite{baerentzen2005signed}. We sample training positions on the surface, near the surface to fit local signed distances, and uniformly throughout the unit cube to constrain the field away from the observations. At each position, we evaluate $f^*$ and train the neural SDF with the mean absolute percentage error (MAPE) loss,
\begin{equation}
    \mathcal{L}_{\text{sdf}} = \mathbb{E}_{\x} \frac{|\sdf(\x) - f^*(\x)|}{|f^*(\x)| + \epsilon},
\end{equation}
where $\epsilon$ prevents division by zero and bounds the weight assigned to near-surface samples. The inverse-distance weighting emphasizes accurate fitting near the surface while retaining supervision throughout the scene volume even for non-near-surface samples.

We next initialize appearance without changing the pretrained geometry. We freeze the SDF and optimize only the color-field parameters by rendering the training views and minimizing the photometric loss in Eq.~\eqref{eq:photo}. This allows the color field to fit the images before photometric gradients can update the geometry. The benefit of this stage is evaluated in Tab.~\ref{tab:tnt_ablation}. The resulting geometry and appearance fields provide the starting point for joint refinement (Sec.~\ref{sec:optimization}).

\subsection{Optimization}
\label{sec:optimization}

After pretraining, we unfreeze the geometry and jointly refine both geometry and color fields using the input images by replacing mesh-fitting supervision with the photometric objective of Eq.~\eqref{eq:photo}.
We regularize the SDF with the Eikonal penalty $\mathcal{L}_{\text{eik}}$~\cite{gropp2020eikonal} and the curvature penalty $\mathcal{L}_{\text{curv}}$ of Neuralangelo~\cite{li2023neuralangelo},
\begin{equation}
\left\{
\begin{array}{lll}
        \mathcal{L}_{\text{eik}} &=& \mathbb{E}_{\x} \left(\|\nabla f(\x)\|_2 - 1\right)^2, \\
        \mathcal{L}_{\text{curv}} &=& \mathbb{E}_{\x} \left|\nabla^2 f(\x)\right|.
\end{array}
\right.
    \label{eq:eik}
\end{equation}
The Eikonal term encourages a unit gradient norm of the SDF, while the curvature term penalizes the SDF Laplacian to encourage smooth surfaces. We reduce the curvature weight during refinement to allow fine surface details to emerge. Each penalty is averaged over samples along each ray and then over the ray batch.

In addition to the image-based refinement, we optionally supervise geometry with the FGM depth predictions.
Let $D^*(\rr)$ denote the predicted depth represented as the distance along camera ray $\rr$, and let $t_i$ be the distance of sample $i$ from the camera. We render depth as the opacity-normalized mean of the foreground sample distances and compare it with $D^*(\rr)$ using an $\ell_1$ loss,
\begin{equation}
    \mathcal{L}_{\text{depth}} = \frac{1}{|\mathcal{R}|} \sum_{\rr \in \mathcal{R}_D} \left|\frac{\sum_i T_i \alpha_i t_i}{\sum_i T_i \alpha_i} - D^*(\rr)\right|.
    \label{eq:depth}
\end{equation}
Here, the sums over $i$ include only foreground samples, and $\mathcal{R}_D \subseteq \mathcal{R}$ contains rays with valid depth targets inside the scene bounds and sufficient accumulated foreground opacity. The loss is normalized by the full ray-batch size $|\mathcal{R}|$, rather than the number of valid depth targets. We reduce its weight during refinement to weaken the influence of the coarse depth predictions.

The complete refinement objective is
\begin{equation}
    \begin{aligned}
        \mathcal{L} ={}& \mathcal{L}_{\text{photo}} + \lambda_{\text{depth}} \mathcal{L}_{\text{depth}}
        + \lambda_{\text{eik}} \mathcal{L}_{\text{eik}} + \lambda_{\text{curv}} \mathcal{L}_{\text{curv}},
    \end{aligned}
    \label{eq:loss}
\end{equation}
where $\lambda_{\text{depth}}=0$ when depth supervision is disabled.

\subsection{Implementation}
\label{sec:implementation}

\ours{} is implemented in CUDA on top of the INGP codebase~\cite{muller2022instant}. The SDF is represented by a multiresolution hash encoding and a shallow MLP, and a second shallow MLP predicts color from the SDF features and the viewing direction. Ray samples are placed in cells of an occupancy grid derived from the SDF and refined by importance sampling as in NeuS~\cite{wang2021neus}, and training rays are drawn in proportion to the per-image photometric error. Following Neuralangelo~\cite{li2023neuralangelo}, we compute SDF derivatives numerically and activate the hash levels from coarse to fine. In the same spirit, we blur the target images at the start of refinement and sharpen them progressively, and we reduce the curvature weight as finer hash levels become active, so that the smoothness prior does not suppress fine detail. The depth weight decays linearly to zero, so that the coarse depth predictions mainly guide the early stage of refinement. We use $\lambda_{\text{eik}} = 0.1$ and an initial $\lambda_{\text{curv}} = 4 \times 10^{-4}$ in all experiments. We extract the final mesh from the SDF with marching cubes~\cite{lorensen1998marching}.

Content outside the reconstruction cube is modeled by a separate NeRF++ background field~\cite{zhang2020nerf++}, composited behind the foreground using the remaining transmittance. We predict depth maps with Depth Anything 3~\cite{lin2026da3} (DA3), conditioned on the known camera poses. Where DA3's confidence is reliable, we discard low-confidence predictions before constructing the watertight mesh. The supplementary material (Sec.~\ref{sec:supp_implementation}) lists the loss weights and remaining settings.

%% file: sec/4_experiments.tex
\section{Experiments}
\label{sec:experiments}

We evaluate \ours{} by comparing the reconstruction accuracy and time with prior methods, then examine the role of coarse geometry initialization and the effects of appearance pretraining and depth supervision.

\subsection{Setup}
\paragraph{Datasets.}
Our main benchmark is Skoltech3D~\cite{voynov2023skoltech3d}, whose structured-light scans resolve the fine relief we aim to reconstruct. We select ten objects with sharp relief and mostly non-specular appearance. NeRF Synthetic~\cite{mildenhall2021nerf} provides exact reference meshes and a broader range of shapes and appearances. We use all eight scenes, with 100 training images per scene and ground-truth meshes from the original Blender scenes. Six Tanks\&Temples~\cite{knapitsch2017tnt} (TnT) scenes test reconstruction at larger scales and provide the setting for our ablations. Additional results on DTU~\cite{jensen2014dtu} are provided in the supplementary material (Sec.~\ref{sec:supp_dtu}).

\paragraph{Baselines.}
We compare against the GS-based surface reconstruction methods PGSR~\cite{chen2025pgsr} and Gaussian Wrapping~\cite{gomez2026gaussianwrapping} (GW), and the neural SDF method NeuS~\cite{wang2021neus}. PGSR and GW provide the minute-scale accuracy--time comparisons, while NeuS serves as a reference for longer-running SDF optimization. We examine the effect of initialization separately using variants of our own model.

\paragraph{Metrics.}
We measure Skoltech3D precision, recall, and F1-score~\cite{knapitsch2017tnt} at a $0.5$\,mm threshold. On NeRF Synthetic, we report symmetric mean nearest-neighbor Chamfer distance (CD) in $10^{-3}$ Blender units, using 2.5 million points per mesh sampled by virtual scanning from the 200 test views~\cite{tang2023nerf2mesh}. TnT uses GW's virtual-scanning evaluation~\cite{gomez2026gaussianwrapping} and the dataset's per-scene F1 thresholds. Methods share the same evaluation protocol within each benchmark. Our reconstruction times include depth prediction, mesh construction, both pretraining stages, and photometric optimization, and exclude the final mesh extraction. Times on Skoltech3D and NeRF Synthetic are per-scene means on one RTX~5090, rounded to the nearest whole minute or hour. TnT combines published timings with our runs (Tab.~\ref{tab:tnt}), whose timings are not a matched-hardware comparison.

\subsection{Main results}

\begin{figure*}[t]
    \centering
    \includegraphics[width=\linewidth]{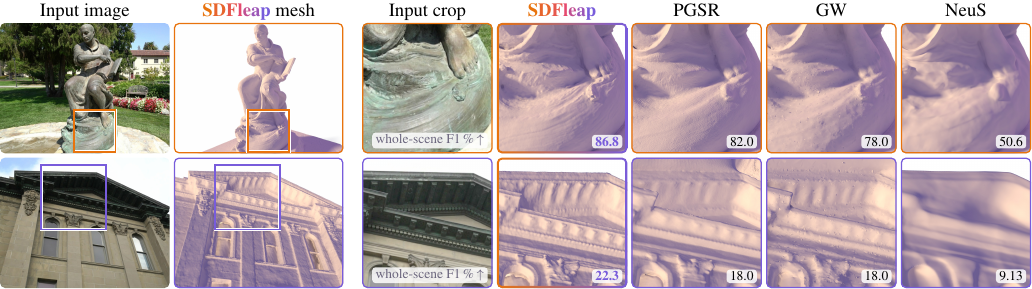}
    \caption{\textbf{Qualitative comparison on Tanks\&Temples.} Ignatius (top) and Courthouse (bottom), arranged as in Fig.~\ref{fig:skoltech_res}, with input crops replacing GT. \ours{} recovers Ignatius's toes and wavy base ridges, and Courthouse's rows of blocks under the roof edge.}
    \label{fig:tnt_result}
\end{figure*}

\paragraph{Skoltech3D.}
\ours{} achieves a mean F1-score of $74.4\%$, exceeding GW by $10.1$ percentage points while taking about $12$ minutes against GW's $14$ minutes per scene (Tab.~\ref{tab:skoltech}). Both mean precision and recall increase, with the larger gain in precision, so the improved surface accuracy does not come with reduced coverage. Figure~\ref{fig:skoltech_res} shows what this difference means for fine relief. The pot's rosette is flattened by the baselines but remains recognizable in our reconstruction, and we recover more of the scales on the snail's foot than PGSR and GW. On these objects, \ours{} improves geometric accuracy over the evaluated GS methods without increasing reconstruction time.

\paragraph{NeRF Synthetic.}
On NeRF Synthetic, \ours{} achieves a mean CD of $3.23$, a $30.5\%$ reduction relative to GW, and the lowest error on five of eight scenes (Tab.~\ref{tab:nerf_synthetic}). The qualitative results show small structures, such as the gear teeth of Lego and the braided carving on Chair (Fig.~\ref{fig:nerf_synthetic}). On Materials, strong specularities make it difficult for photometric refinement to distinguish errors in geometry from changes in appearance. Geometry pretraining does not resolve this ambiguity, and NeuS and GW achieve much lower error on this scene. Unlike on Skoltech3D, our improvement over GW in mean CD requires a small increase in runtime, taking about $8$ rather than $7$ minutes per scene.

\paragraph{Tanks\&Temples.}
The TnT results are more mixed. \ours{} has the highest F1-score on Courthouse, Ignatius, and Meetingroom, but its mean of $50.3\%$ remains below the $53.0\%$ reported for both GS baselines (Tab.~\ref{tab:tnt}). The difference is dominated by Barn, where our score of $42.5\%$ is well below GW's $67.0\%$, and this shortfall outweighs gains on other scenes. We examine the effect of depth guidance on Barn in the ablations below. Figure~\ref{fig:tnt_result} shows local detail recovered on Ignatius and Courthouse. These examples show that sharper local features do not necessarily translate into a higher overall reconstruction score on larger scenes.

\begin{table}[t]
  \centering
  \footnotesize
  \setlength{\tabcolsep}{3pt}
  \begin{adjustbox}{max width=\columnwidth}
    \begin{tabular}{lcccc}
      \toprule
      Scene & PGSR~\cite{chen2025pgsr} & GW~\cite{gomez2026gaussianwrapping} & NeuS~\cite{wang2021neus} & \ours{} \\
      \midrule
      Barn        & \second{65.0} & \best{67.0} & 13.3 & 42.5 \\
      Caterpillar & \best{50.0} & \best{50.0} & 23.2 & \second{44.7} \\
      Courthouse  & \second{18.0} & \second{18.0} & 9.13 & \best{22.3} \\
      Ignatius    & \second{82.0} & 78.0 & 50.6 & \best{86.8} \\
      Meetingroom & 35.0 & \second{41.0} & 2.54 & \best{45.0} \\
      Truck       & \best{66.0} & \second{63.0} & 36.6 & 60.8 \\
      \midrule
      Mean        & \best{53.0} & \best{53.0} & 22.6 & \second{50.3} \\
      Time        & 45\,min & 27\,min & 6\,h$^\dagger$ & 40\,min \\
      \bottomrule
    \end{tabular}
  \end{adjustbox}
  \caption{\textbf{Tanks\&Temples F1-score} ($\uparrow$, \%) under the virtual-scanning evaluation of GW~\cite{gomez2026gaussianwrapping} at the TnT per-scene thresholds. PGSR and GW scores (GW from its full-scene meshes) and times are published values~\cite{gomez2026gaussianwrapping}, with scores padded to three significant digits. NeuS is our run, scored with the same evaluation code. Best F1-score in \best{bold}, second best \second{underlined}. $^\dagger$On an RTX~4090.}
  \label{tab:tnt}
\end{table}

\subsection{Ablations}
\label{sec:ablations}

\begin{figure*}[t]
  \centering
  \includegraphics[width=\linewidth]{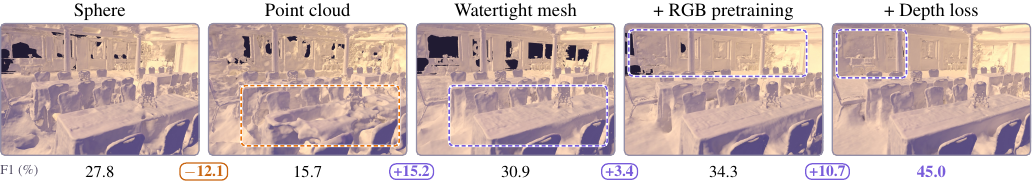}
  \caption{\textbf{Qualitative ablation on Tanks\&Temples Meetingroom.} The mesh of each row of Tab.~\ref{tab:tnt_ablation} in one crop of a training view, with the scene F1 (\%) below and its change in points between columns. A dashed box marks the main change from the left column: amber worse, violet better; holes show the dark background. Point-cloud pretraining adds spurious surfaces on the tables and chairs. Watertight-mesh pretraining avoids them but leaves larger holes in the windows, which RGB pretraining shrinks and the depth loss (full \ours{}) closes.}
  \label{fig:tnt_ablation_vis}
\end{figure*}

\paragraph{Geometry initialization.}
\label{sec:geom_init_abl}
Our watertight mesh pretraining improves mean F1-score from $41.0$ to $46.1$ and improves results on all six scenes relative to sphere initialization (Tab.~\ref{tab:tnt_ablation}). Point-cloud pretraining has a lower mean of $43.1$, despite outperforming mesh initialization on four scenes, because it performs substantially worse on Courthouse and Meetingroom. The mesh's advantage is more consistent improvement across these tested scenes, rather than achieving uniformly higher accuracy.

The benefit also depends on the scene. Sphere initialization already reconstructs Ignatius well, and neither pretraining alternative changes its score much.
On Meetingroom, mesh pretraining recovers ground that remains fragmented with sphere initialization (Fig.~\ref{fig:tnt_ablation_vis}). Initialization thus affects surface completeness as well as local detail.

\begin{figure*}[t]
  \centering
  \includegraphics[width=\textwidth]{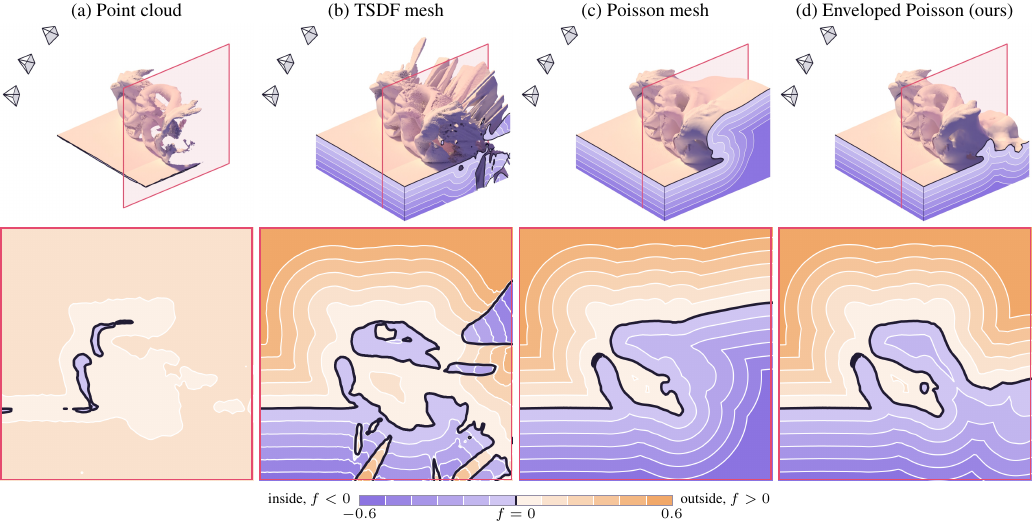}
  \caption{\textbf{Geometry initialization on Skoltech3D dragon.} Top: initial solids within the unit cube, with input cameras on the left and the unobserved back on the right. The surfaces are pretrained SDF zero sets in (a,b) and watertight meshes in (c,d). Bottom: SDF values on the rose-marked slice near the tail, where violet denotes the interior ($f < 0$) and amber the exterior ($f > 0$). Black curves mark $f = 0$, with color bands spaced by $0.1$. Point-cloud pretraining (a) leaves a thin shell and near-zero values away from the surface. The open TSDF mesh (b) introduces fragments and spurious zero crossings. The Poisson mesh (c) extends far into the unobserved back, while enveloped Poisson (d, ours) keeps the completed surface closer to the observations.}
  \label{fig:init_comparison}
\end{figure*}

Figure~\ref{fig:init_comparison} shows initialization errors away from the observed surface. Point fitting and open TSDF meshes leave poorly constrained signed fields, whereas plain Poisson reconstruction closes the surface but extends into unobserved regions. Our initialization limits these extensions while retaining a closed surface. This example shows the completion behavior of different initializations.

\begin{table}[t]
  \centering
  \footnotesize
  \setlength{\tabcolsep}{2.5pt}
  \begin{tabular}{lccccccc}
    \toprule
    Variant & Barn & Cat. & Court. & Ign. & Meet. & Truck & Mean \\
    \midrule
    Sphere & 34.3 & 41.4 & 17.0 & 84.8 & 27.8 & 40.9 & 41.0 \\
    Point cloud & 42.9 & 43.4 & 11.1 & \best{87.3} & 15.7 & 58.2 & 43.1 \\
    Watertight mesh & 39.6 & 42.0 & 20.8 & 86.1 & 30.9 & 57.3 & 46.1 \\
    \midrule
    + RGB pretraining & \best{44.2} & 41.6 & 20.3 & 87.0 & 34.3 & 59.5 & 47.8 \\
    + Depth loss & 42.5 & \best{44.7} & \best{22.3} & 86.8 & \best{45.0} & \best{60.8} & \best{50.3} \\
    \bottomrule
  \end{tabular}
  \caption{\textbf{Ablation on Tanks\&Temples.} F1-score ($\uparrow$, \%) with the virtual-scanning evaluation of GW~\cite{gomez2026gaussianwrapping} at the TnT per-scene thresholds. The first three rows pretrain only the SDF, on a sphere (sign flipped for the indoor Meetingroom), the depth points (SIREN loss~\cite{sitzmann2020siren}), or our watertight mesh, without depth loss. The last two rows successively add RGB pretraining and depth supervision to the watertight-mesh variant. Each entry is one run. Best in \best{bold}.}
  \label{tab:tnt_ablation}
\end{table}

\paragraph{Staged pretraining.}
Adding RGB pretraining increases mean F1-score from $46.1$ to $47.8$ (Tab.~\ref{tab:tnt_ablation}), a smaller gain than that from mesh initialization. Barn and Meetingroom benefit most, while Caterpillar and Courthouse decline slightly. On Meetingroom, the additional stage reduces holes left after SDF pretraining (Fig.~\ref{fig:tnt_ablation_vis}). Since the SDF is frozen during RGB pretraining, the improved geometry is obtained during subsequent joint optimization.

\paragraph{Additional depth supervision.}
Most of the mean improvement over sphere initialization is obtained before adding depth supervision~\cite{yu2022monosdf}. SDF and RGB pretraining together raise the mean F1-score from $41.0$ to $47.8$ before depth supervision is added. Continued depth guidance using the loss in Sec.~\ref{sec:optimization} further raises the mean F1-score to $50.3$ (Tab.~\ref{tab:tnt_ablation}). The largest gain is on Meetingroom, where the loss closes holes that remain after pretraining (Fig.~\ref{fig:tnt_ablation_vis}). On simpler shapes such as Barn, the F1-scores decrease slightly with the depth supervision, but most of the gap to GW remains even without it.

%% file: sec/5_conclusion.tex
\section{Conclusion}
\label{sec:conclusion}

We presented \ours{}, a method for detailed neural surface reconstruction in minutes. Our controlled experiment shows that a coarse starting shape can accelerate fine-detail recovery, reducing the optimization effort spent on acquiring global geometry. We developed an initialization pipeline that constructs a watertight mesh from feedforward depth predictions while respecting observed surfaces and free space, then pretrains geometry and appearance before joint refinement. On the evaluated Skoltech3D and NeRF Synthetic datasets, \ours{} improves geometric accuracy over the evaluated GS baselines while recovering fine detail within minutes. These results highlight the importance of coarse initialization in improving the accuracy--time tradeoff of neural SDF reconstruction.

\paragraph{Limitations.} Our method cannot faithfully reconstruct highly specular objects due to photometric ambiguity. Stronger weights on depth supervision and curvature regularization may help in such cases. Additionally, \ours{} has difficulty reconstructing thin parts in large scenes. This is due to the need to integrate a finite number of samples along the ray. Casting more samples per ray should help at the expense of increased computation. Extending the accuracy--time gains to these difficult cases remains an open direction.

%% file: sec/supplement.tex
\raggedbottom
\renewcommand{\thesection}{\Alph{section}}
\renewcommand{\thefigure}{S\arabic{figure}}
\renewcommand{\thetable}{S\arabic{table}}
\twocolumn[{%
  \centering
  {\Large\textbf{\thetitle}\\
  \vspace{0.5em}Supplementary Material\\}
  \vspace{1.5em}
  \begin{minipage}{\textwidth}
\centering
\includegraphics[width=0.96\linewidth]{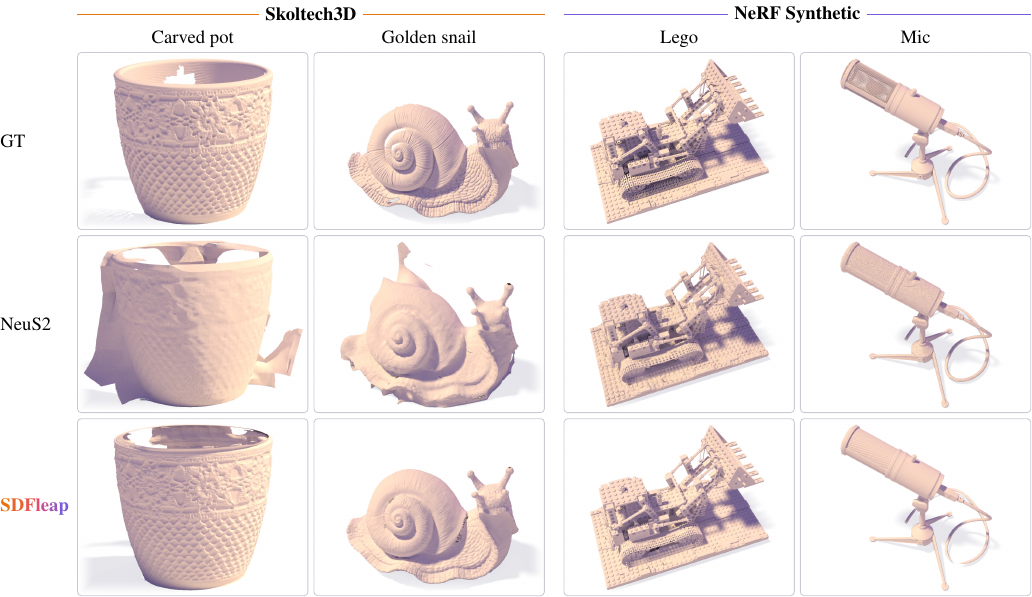}
\captionof{figure}{\textbf{Full meshes at comparable reconstruction times.} GT is the reference scan or Blender mesh. We remove the supporting table from both reconstructions of each scanned object for display. The diamond pattern on the pot is distinct on our mesh but faint on the mesh of NeuS2~\cite{wang2023neus2}. NeuS2 preserves the loop of cable beside the mic stand, while our mesh leaves a gap.}
  \label{fig:supp_neus2}
  \end{minipage}

  \medskip
  \begin{minipage}{\textwidth}
  \captionsetup{type=table}
  \centering
\footnotesize
\setlength{\tabcolsep}{2pt}
\begin{tabular*}{\linewidth}{@{\extracolsep{\fill}}l*{12}{r}@{}}
    \toprule
  \shortstack[l]{Skoltech3D\\F1 ($\uparrow$, \%)} & \shortstack{Castle\\land} & \shortstack{Chicken\\toy} & Dragon & \shortstack{Golden\\snail} & \shortstack{Carved\\pot} & \shortstack{Ribbed\\flowerpot} & \shortstack{Castle\\towers} & \shortstack{Starry\\jug} & \shortstack{Relief\\kettle} & \shortstack{Braided\\box} & Mean & Time (s) \\
  \midrule
  NeuS2 & 32.8 & 33.8 & 66.1 & 54.1 & 49.9 & 53.2 & 29.8 & 58.5 & 62.9 & 82.7 & 52.4 & 677 \\
  \ours{} & \best{64.2} & \best{58.7} & \best{80.0} & \best{85.0} & \best{69.0} & \best{74.2} & \best{60.7} & \best{74.5} & \best{83.6} & \best{93.7} & \best{74.4} & 728 \\
  \bottomrule
\end{tabular*}\par\smallskip
\begin{tabular*}{\linewidth}{@{\extracolsep{\fill}}l*{10}{r}@{}}
  \toprule
  \shortstack[l]{NeRF Synthetic\\CD ($\downarrow$)} & Chair & Drums & Ficus & Hotdog & Lego & Materials & Mic & Ship & Mean & Time (s) \\
  \midrule
  NeuS2 & 2.34 & 5.97 & 2.92 & 5.94 & 3.27 & \best{6.48} & \best{2.35} & 6.38 & 4.46 & 449 \\
  \ours{} & \best{1.32} & \best{3.98} & \best{1.77} & \best{3.95} & \best{2.32} & 7.51 & 2.44 & \best{2.55} & \best{3.23} & 465 \\
    \bottomrule
  \end{tabular*}
  \caption{\textbf{Geometry accuracy at comparable reconstruction times.} F1 uses a $0.5$\,mm threshold, and Chamfer distance (CD) is in $10^{-3}$ Blender units. Times are per-scene means on RTX~5090 GPUs. Better in \best{bold}.}
  \label{tab:supp_neus2}
  \end{minipage}
  \vspace{1.5em}
}]

\section{Comparison with NeuS2}
\label{sec:supp_neus2}

\begin{figure*}[t]
  \begin{minipage}{\textwidth}
  \centering
  \includegraphics[width=\linewidth]{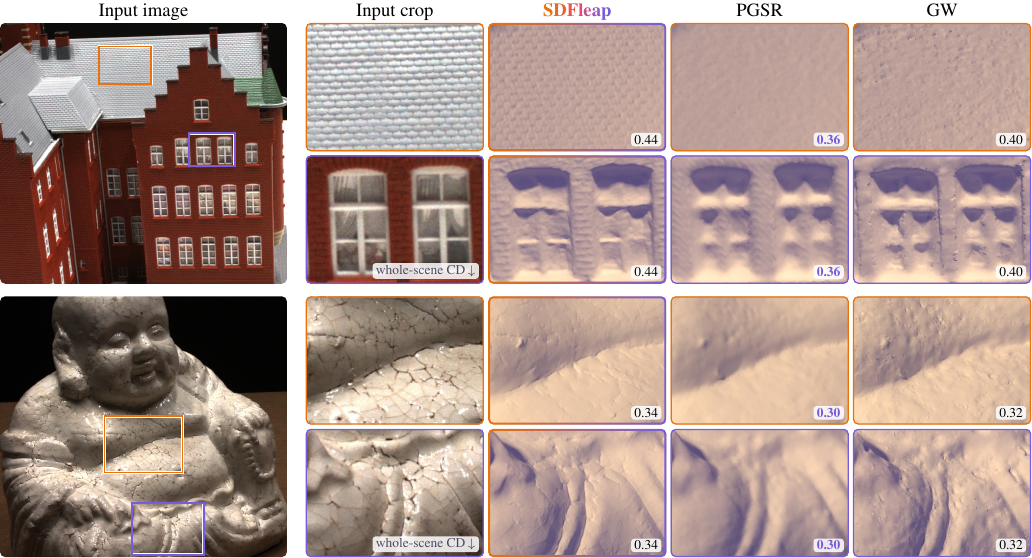}
  \captionof{figure}{\textbf{Surface detail on DTU.} Scan 24 (top) and scan 114 (bottom). Left: the input image with two regions boxed. Right: each region in the input and on the three meshes, rendered from the input camera under the same lighting. Corner numbers are whole-scene Chamfer distances ($\downarrow$, mm) from Tab.~\ref{tab:supp_dtu}, with the lowest one highlighted. PGSR~\cite{chen2025pgsr} and GW~\cite{gomez2026gaussianwrapping} score better on both scans. PGSR smooths out the roof tiles and glaze cracks, and GW shows few of them among small jagged facets.}
  \label{fig:supp_dtu}
  \end{minipage}

  \medskip
  \begin{minipage}{\textwidth}
  \captionsetup{type=table}
  \centering
  \footnotesize
  \setlength{\tabcolsep}{1.5pt}
  \begin{tabular*}{\linewidth}{@{}l@{\extracolsep{\fill}}*{17}{r}@{}}
    \toprule
    Scan & 24 & 37 & 40 & 55 & 63 & 65 & 69 & 83 & 97 & 105 & 106 & 110 & 114 & 118 & 122 & Mean & Time \\
    \midrule
    PGSR & \best{0.36} & \second{0.57} & 0.38 & \second{0.33} & 0.78 & 0.58 & \second{0.50} & 1.08 & \best{0.63} & 0.59 & 0.46 & \best{0.54} & \best{0.30} & \second{0.38} & \best{0.34} & \second{0.52} & 12\,min \\
    GW & 0.40 & \best{0.51} & \best{0.27} & \best{0.32} & 0.81 & \best{0.46} & \best{0.45} & \second{1.04} & \second{0.65} & \best{0.52} & \best{0.33} & 0.59 & 0.32 & \best{0.33} & \best{0.34} & \best{0.49} & 18\,min \\
    NeuS & 1.00 & 1.37 & 0.93 & 0.43 & 1.10 & 0.65 & 0.57 & 1.48 & 1.09 & 0.83 & 0.52 & 1.20 & 0.35 & 0.49 & 0.54 & 0.84 & 6\,h \\
    PR-NeuS & \second{0.38} & 1.21 & 0.55 & 0.39 & \best{0.69} & 0.93 & 0.55 & \best{0.96} & 0.77 & 0.61 & 0.55 & 0.77 & \second{0.31} & 0.49 & 0.44 & 0.64 & 5\,min \\
    \midrule
    \ours{} & 0.44 & \best{0.51} & \second{0.31} & \best{0.32} & \second{0.72} & \second{0.50} & 0.55 & 1.07 & 0.94 & \second{0.57} & \second{0.41} & \second{0.56} & 0.34 & \second{0.38} & \second{0.35} & 0.53 & 9\,min \\
    \bottomrule
  \end{tabular*}
  \caption{\textbf{Surface accuracy and time on DTU.} Chamfer distance in mm ($\downarrow$) and mean reconstruction time per scan. Baseline distances are the published results of PGSR~\cite{chen2025pgsr}, Gaussian Wrapping (GW)~\cite{gomez2026gaussianwrapping} at 30k steps, NeuS~\cite{wang2021neus} without masks, and PR-NeuS~\cite{xu2023prneus}. All times are measured on one RTX~5090, except the published time of PR-NeuS. Best in \best{bold}, second best \second{underlined}.}
  \label{tab:supp_dtu}
  \end{minipage}
\end{figure*}

Like \ours{}, NeuS2~\cite{wang2023neus2} uses a multiresolution hash grid to fit a neural SDF in minutes. We therefore compare reconstruction accuracy at similar runtimes, giving NeuS2 about as much time to train as \ours{} takes for initialization and photometric refinement combined. To match the mean time per scene on each dataset, we train NeuS2 for $84{,}000$ steps on Skoltech3D~\cite{voynov2023skoltech3d} without masks and $52{,}500$ on NeRF Synthetic~\cite{mildenhall2021nerf} with alpha masks. We extract meshes on a $2048^3$ grid for both methods.

At this budget, \ours{} has higher F1 on all ten Skoltech3D objects, with a mean of $74.4\%$ against $52.4\%$ for NeuS2 (Tab.~\ref{tab:supp_neus2}). On NeRF Synthetic, our mean Chamfer distance is $3.23$ against $4.46$, but NeuS2 has lower error on Materials and Mic. On Mic, our mesh leaves a gap in the thin loop of cable that NeuS2 preserves (Fig.~\ref{fig:supp_neus2}).

\begin{figure*}[t]
  \begin{minipage}{\textwidth}
  \centering
  \includegraphics[width=\linewidth]{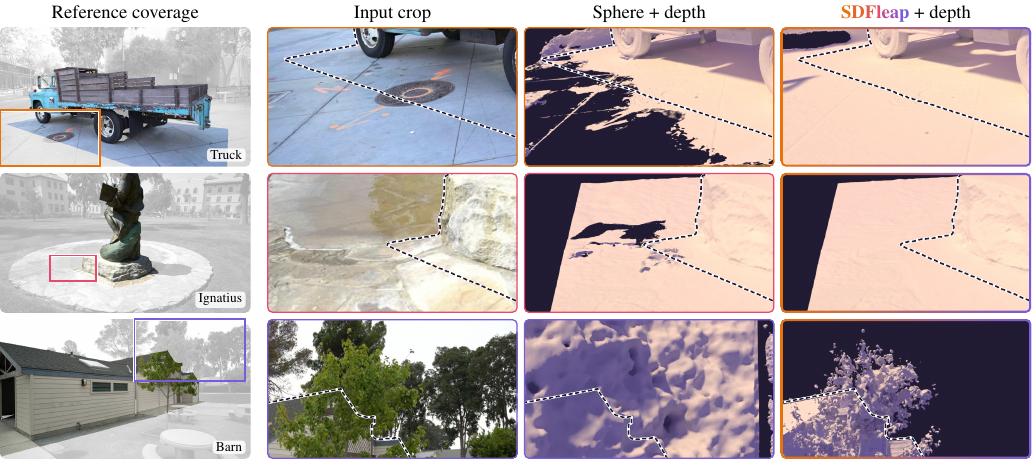}
  \captionof{figure}{\textbf{Scene coverage with depth supervision.} Left: color marks the scored region, where the reference scan projects onto the photograph. Right: the boxed region in the input and in the sphere and \ours{} meshes of Tab.~\ref{tab:supp_sphere_depth} that use the depth loss. Dashed lines separate the scored region (colored at left) from the unscored surroundings. On Truck, the sphere leaves holes (dark) in the pavement, mostly outside the scored region, and \ours{} recovers most of this pavement. On Ignatius, the sphere mesh misses a patch of paving outside the scored region. On Barn, a spurious surface hides the tree in the sphere mesh, yet the sphere has the higher F1 on Barn.}
  \label{fig:supp_sphere_depth}
  \end{minipage}

  \medskip
  \begin{minipage}{\textwidth}
  \captionsetup{type=table}
  \centering
  \footnotesize
  \begin{tabular*}{\linewidth}{@{}l@{\extracolsep{\fill}}crrrrrrr@{}}
    \toprule
    Initialization & Depth loss & Barn & Caterpillar & Courthouse & Ignatius & Meetingroom & Truck & Mean \\
    \midrule
    Sphere                & No  & 34.3 & 41.4 & 17.0 & 84.8 & 27.8 & 40.9 & 41.0 \\
    Ours                  & No  & 44.2 & 41.6 & 20.3 & \best{87.0} & 34.3 & 59.5 & 47.8 \\
    \midrule
    Sphere                & Yes & \best{44.9} & \best{45.5} & 20.4 & 86.7 & 42.8 & 58.0 & 49.7 \\
    Ours                  & Yes & 42.5 & 44.7 & \best{22.3} & 86.8 & \best{45.0} & \best{60.8} & \best{50.3} \\
    \bottomrule
  \end{tabular*}
  \caption{\textbf{Effect of depth supervision on Tanks\&Temples.} F1 ($\uparrow$, \%) with the virtual-scanning evaluation of GW~\cite{gomez2026gaussianwrapping} at the per-scene thresholds. Best in each column in \best{bold}.}
  \label{tab:supp_sphere_depth}
  \end{minipage}
\end{figure*}

\section{Results on DTU}
\label{sec:supp_dtu}

We train \ours{} without foreground masks on the 15 standard DTU~\cite{jensen2014dtu} scans and use the masks only to postprocess each extracted mesh. We keep the faces inside the visual hull that at least three input views see. \ours{} reaches a mean Chamfer distance close to those of PGSR~\cite{chen2025pgsr} and Gaussian Wrapping (GW)~\cite{gomez2026gaussianwrapping} while reconstructing each scan in minutes (Tab.~\ref{tab:supp_dtu}).

Like \ours{}, PR-NeuS~\cite{xu2023prneus} starts the optimization from predicted geometry. A generalizable network trained on other DTU scans predicts local SDFs, which PR-NeuS fuses into one global SDF. PR-NeuS then learns a residual to this SDF on a hash grid. Its code is not released and it reports Chamfer distances only on DTU, so we compare with its published scores and leave it out of Fig.~\ref{fig:supp_dtu}. \ours{} is more accurate on nine of the 15 scans and has a lower mean Chamfer distance, $0.53$ against $0.64$\,mm. PR-NeuS is faster, taking 5 minutes per scan against our 9.

PGSR and GW have lower Chamfer distances than \ours{} on scans 24 and 114, yet our meshes show more of the fine relief in these scans (Fig.~\ref{fig:supp_dtu}). On the model building in scan 24, the rows of roof tiles are distinct on our mesh and nearly flat on PGSR's, and the horizontal window bars are sharper on our mesh. On the seated figure in scan 114, some of the cracks in the glaze appear as fine grooves on our mesh but not on PGSR's. GW reconstructs the window bars about as sharply as \ours{}. Its roof, however, shows no distinct rows of tiles, and only a few of the glaze cracks appear on its mesh. These examples suggest that DTU's Chamfer distance changes little with such fine relief. Skoltech3D's reference scans resolve this relief, and the main paper evaluates fine detail there.

\section{Sphere Initialization with Depth Supervision}
\label{sec:supp_sphere_depth}

\begin{figure*}[t]
  \centering
  \includegraphics[width=\linewidth]{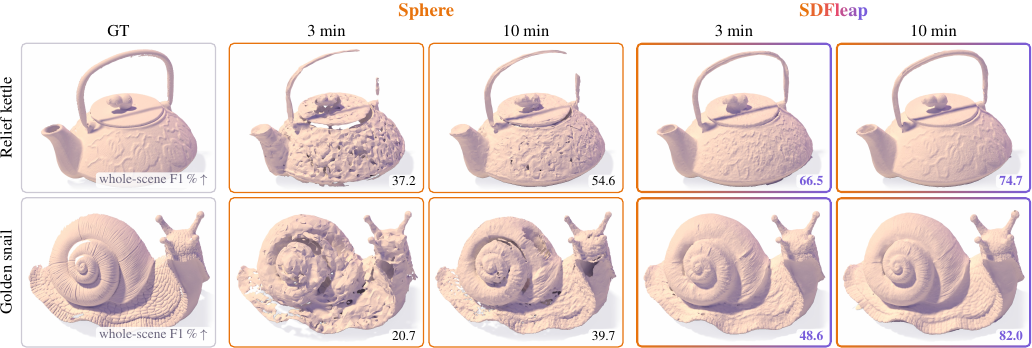}
  \caption{\textbf{Sphere initialization and \ours{} after 3 and 10 minutes on Skoltech3D.} Each row shows the reference scan (GT), then the sphere and \ours{} meshes after 3 and 10 minutes, for Relief kettle (top) and Golden snail (bottom). Neither method uses the depth loss, and each uses the coarse-to-fine schedule designed for its starting shape (Sec.~\ref{sec:supp_sphere_init}). The times of \ours{} include its initialization. Corner numbers are whole-scene F1-scores ($\uparrow$, \%) at a $0.5$\,mm threshold. After 10 minutes, the sphere is still completing the overall shape, with a gap in the kettle's handle and holes in the snail's foot and shell. \ours{} starts from the overall shape and shows the kettle's relief and the snail's scales after 10 minutes.}
  \label{fig:supp_sphere_init}
\end{figure*}

In the ablation of the main paper (Tab.~\ref{tab:tnt_ablation}), only the full \ours{} uses the depth loss. To see how much this loss helps sphere initialization, we also train the sphere baseline on Tanks\&Temples~\cite{knapitsch2017tnt} with it, using the same Depth Anything 3 (DA3)~\cite{lin2026da3} predictions as \ours{}. Depth supervision improves sphere initialization on all six scenes (Tab.~\ref{tab:supp_sphere_depth}). The gap in mean F1 between the sphere and our initialization is $6.8$ points when neither uses the loss and $0.6$ points when both do. With the loss, the sphere reaches $49.7\%$ against $50.3\%$ for \ours{} and scores higher on Barn and Caterpillar.

These close scores do not mean that the sphere reconstructs the scenes as well as our initialization does. The benchmark compares each reconstruction only with a reference scan that covers part of the scene, so differences elsewhere do not change the score. On Ignatius, for example, the reference scan covers the statue and its base but not the surrounding pavement. The two initializations score almost the same ($86.7\%$ and $86.8\%$), yet the sphere mesh misses a patch of paving that \ours{} reconstructs (Fig.~\ref{fig:supp_sphere_depth}). On Truck, the sphere also leaves holes in the pavement, mostly outside the scored region.

The sphere leaves these holes even with depth supervision, because its surface has to grow until it reaches the ground. Both the photometric and the depth loss act only through ray samples, and we place these samples only near the current surface (Sec.~\ref{sec:supp_implementation}). Where the surface has not yet reached the pavement, the background field can already explain the pavement's color, so filling the hole barely reduces the photometric error. The rays through the hole also have no samples near the depth that DA3 predicts, so the depth loss cannot act there either, and the hole can persist. Our initial mesh already contains this pavement, so both losses act on it from the start of refinement. The depth loss thus improves the sphere where its surface already lies near the observed geometry, while the initial mesh also supplies the surfaces that a growing sphere does not reach.

\section{Sphere Initialization on Skoltech3D}
\label{sec:supp_sphere_init}

\begin{figure}[t]
  \centering
  \includegraphics{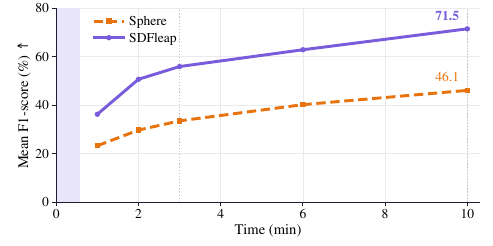}
  \caption{\textbf{Mean F1-score over time on Skoltech3D.} F1-score ($\uparrow$, \%) of sphere initialization and \ours{} at a $0.5$\,mm threshold, averaged over the ten objects. The shaded interval marks the mean time that \ours{} spends on initialization in this comparison, and dotted lines mark the times shown in Fig.~\ref{fig:supp_sphere_init}. After 3 minutes, \ours{} already scores higher than the sphere after 10 minutes.}
  \label{fig:supp_sphere_curve}
\end{figure}

In the controlled experiment of Fig.~\ref{fig:sdf_global} of the main paper, an SDF initialized from a sphere spends most of its training forming the overall shape, whereas one initialized from a smoothed ground truth reaches comparable accuracy several times faster. We test whether this holds on real objects, with our initial mesh in place of the smoothed ground truth. On each of the ten Skoltech3D objects, we train our model for 10 minutes from a sphere and from our initial mesh (\ours{}), and we measure the F1-score at several times during training. As in the main paper, the time of \ours{} includes its initialization. Unlike in the main paper, both methods sample training rays uniformly, fit unblurred target colors, and use no depth loss (Sec.~\ref{sec:supp_implementation}). We make these changes to focus the comparison on the two initializations. Without the depth loss, the depth predictions reach \ours{} only through its initial mesh.

Each method uses the coarse-to-fine schedule designed for its starting shape. For the sphere, we follow Neuralangelo~\cite{li2023neuralangelo}, a widely used hash-grid SDF method that starts from a sphere. We place the sphere as Neuralangelo does, at the center of the object's bounding sphere and with half its radius, and use the schedule of Neuralangelo's released DTU configuration. Neuralangelo's authors tuned this schedule for starting from a sphere, and DTU, like Skoltech3D, consists of single objects. The schedule keeps the hash grid coarse early in training so that the sphere can first take on the overall shape. Our initial mesh already has the overall shape, so our schedule activates finer levels from the start of refinement.

\ours{} has a higher mean F1-score than the sphere at every measured time (Fig.~\ref{fig:supp_sphere_curve}). After 3 minutes, it reaches $56.0\%$, already above the $46.1\%$ that the sphere reaches after 10 minutes. Both scores are still rising at 10 minutes, so this experiment compares how quickly the two methods gain accuracy within a fixed time budget. The meshes in Fig.~\ref{fig:supp_sphere_init} show that after 10 minutes, the sphere is still completing the overall shape. Its kettle mesh still has a gap in the handle, and its snail mesh has holes in the foot and shell. With the overall shape still incomplete, the sphere has not yet moved on to fine detail, and its meshes show little of the relief on the kettle or the scales on the snail's foot. \ours{} starts from the overall shape and can recover fine detail right away. By 10 minutes, its meshes show both the relief and the scales.

\section{Plain and Enveloped Poisson Initialization}
\label{sec:supp_plain_poisson}

\begin{figure}[t]
  \centering
  \includegraphics{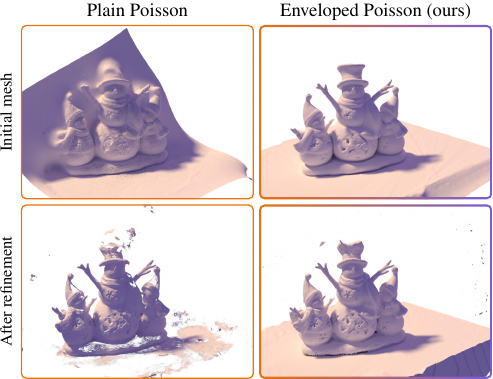}
  \caption{\textbf{Plain and enveloped Poisson initialization on DTU scan 69.} Three snowman figurines on a table, seen from the front. Initial meshes (top) and the meshes refined from them with the same settings (bottom). Left: off-the-shelf screened Poisson reconstruction of an oriented point cloud from the DA3 depths. Right: our initial mesh. Plain Poisson builds a sheet behind the figurines. Refinement removes not only this sheet but also parts of the figurines, and the refined mesh has holes in the large snowman's hat and in the base under the figurines. Our initial mesh has no such sheet, and the mesh refined from it has no such holes.}
  \label{fig:supp_plain_poisson}
\end{figure}

In sparsely observed regions, screened Poisson reconstruction can close the surface with large sheets, and Fig.~\ref{fig:init_comparison} of the main paper shows such a sheet only before refinement. Figure~\ref{fig:supp_plain_poisson} shows what refinement does with one on DTU scan 69. Off-the-shelf screened Poisson reconstruction of an oriented point cloud from the DA3 depths builds a large sheet behind the three figurines. Refinement from this plain mesh removes the sheet, but it also removes parts of the figurines themselves and leaves holes in them. To keep such sheets out of the initial mesh, we bound the Poisson surface by the envelope, the boundary of the volume left after free-space carving (Sec.~\ref{sec:init} of the main paper). Starting from our initial mesh, which contains no such sheet, refinement keeps the figurines intact.

\section{Initialization Failure Case}
\label{sec:supp_limits}

\begin{figure}[t]
  \centering
  \includegraphics{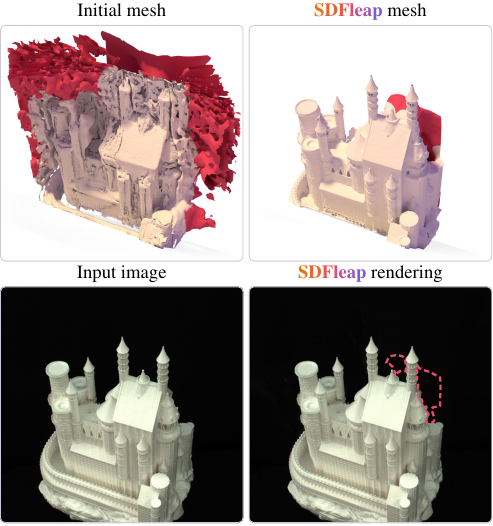}
  \caption{\textbf{A spurious surface that refinement keeps.} Castle towers from Skoltech3D, seen from a training view. Top: the initial mesh built from DA3 depths and the \ours{} mesh, with rose marking surface far from the reference scan. Bottom: the input image and the \ours{} rendering, where the dashed outline marks the rose sheet of the top-right mesh. The rose wall in the initial mesh comes from DA3 depths of the black cloth behind the object. Refinement removes most of it but keeps a sheet that our model renders as black as the cloth.}
  \label{fig:supp_castle}
\end{figure}

\ours{} builds its initial mesh from DA3 depths, so when DA3 gets the coarse geometry wrong, the initial mesh inherits the error. This happens on Skoltech3D, where each object stands in front of a uniform black cloth. Since the cloth has no texture, DA3 places parts of it close to the object. DA3 is also often more confident on the cloth than on the object, so we cannot filter out the cloth by confidence. The depths of the cloth therefore end up in the initial mesh as a wall around the object (Fig.~\ref{fig:supp_castle}, top left).

Refinement removes most of this wall, but only slowly, because a surface in front of the black cloth can render as black as the cloth itself and so barely adds to the photometric loss. On Castle towers, part of the wall survives to the end of training as a sheet beside the towers (Fig.~\ref{fig:supp_castle}, top right). In the \ours{} rendering, this sheet blends into the black cloth (Fig.~\ref{fig:supp_castle}, bottom right), so it shows only in the mesh.

\section{Metrics of the Controlled Experiment}
\label{sec:supp_lag_metrics}

\begin{figure}[t]
  \centering
  \includegraphics{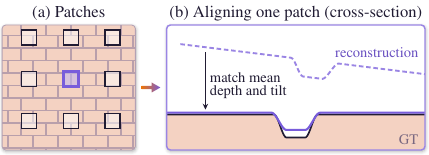}
  \caption{\textbf{Patch alignment for the local F1-score.} (a) Part of the wall with its grid of square patches, each narrower than a brick. (b) A cross-section through the violet patch. The GT is shaded, and violet is the reconstruction before (dashed) and after (solid) alignment. We move the reconstruction to the mean depth and tilt of the GT. ICP then shifts it along the wall by at most a fraction of a brick to line up the joints. The joint that remains too shallow is the error that the F1-score measures.}
  \label{fig:supp_local_f1}
\end{figure}

In the controlled experiment of Fig.~\ref{fig:sdf_global} of the main paper, we reconstruct a synthetic brick wall. At each plotted training step, we extract a mesh and measure the overall shape of the wall and its fine detail separately to see how quickly the optimization recovers each one.

\paragraph{Global Chamfer distance.} To measure the overall shape, we apply the smoothing that produced the Smooth GT initialization to both the reconstruction and the GT. This smoothing flattens most of the brick relief and keeps the shape of the wall. We then sample both smoothed meshes by virtual scanning from viewpoints in front of the wall and report the symmetric mean nearest-neighbor Chamfer distance. We do not align the meshes, so any misplacement of the reconstructed surface counts toward the error.

\paragraph{Local F1-score.} To measure fine detail independently of errors in the overall shape, we score the front surfaces of the unsmoothed meshes in square patches spaced on a grid across the wall. In each patch, we rigidly align the reconstructed surface to the GT (Fig.~\ref{fig:supp_local_f1}). We first match their mean depths and tilts, so an offset along the wall normal does not lower the score. We then refine the alignment with ICP and limit the shift along the wall to a fraction of a brick, because the bricks repeat and a larger shift could match a brick to its neighbor. Finally, we compute the F1-score of the aligned patch, where a sample counts as correct if it lies within a distance threshold of the other surface. We set this threshold well below the depth of the mortar joints, so a joint that is missing or too shallow counts as an error. A patch with little or no reconstructed surface scores zero, and the local F1-score is the mean over all patches.

\section{Evaluation Protocol on Skoltech3D}
\label{sec:supp_sk3d_eval}

The Skoltech3D paper~\cite{voynov2023skoltech3d} describes its evaluation but does not release the code. We therefore implement a protocol that follows this description as closely as the released reference data allow. For example, we test visibility from the input cameras, because the released data do not include the scanner positions that the paper uses. Our scores therefore compare the methods in this paper and are not directly comparable to those in the Skoltech3D paper.

We report precision, recall, and F1-score at $\tau = 0.5$\,mm. The reference scan has holes where the scanner could not see the object, and the dataset closes them with an occluding surface. For precision, we sample each mesh evenly, with one sample per $0.25$\,mm voxel, and keep the samples inside the scan's bounding box that at least one input camera sees. A sample within $\tau$ of the scan is correct. A sample farther away may lie on an unscanned part of the object, so we count it as wrong only if it is also far from the occluding surface, and we drop it otherwise. Recall is the fraction of scan vertices, again one per voxel, that lie within $\tau$ of the mesh. We evaluate the mesh that each method outputs, without removing components, masking, or alignment.

\section{Additional Implementation Details}
\label{sec:supp_implementation}

\paragraph{Depth prediction.} We condition DA3-Giant 1.1~\cite{lin2026da3} on camera intrinsics and poses. We use the official poses for Skoltech3D and NeRF Synthetic, the ground-truth DTU cameras as preprocessed by 2DGS~\cite{huang20242dgs}, and the COLMAP poses from Gaussian Opacity Fields~\cite{yu2024gof} for Tanks\&Temples (TnT). To fit multi-view attention in GPU memory, we resize the long side to 504 pixels and split the views in filename order into nearly equal groups of at most 64. We then align each group's predicted depths to the input camera scale.

To remove noisy surface samples, we discard depths below each group's 40th confidence percentile. On DTU we use the 20th percentile to retain more of the white tabletop. We skip this filter on Skoltech3D, where DA3 often assigns higher confidence to the background cloth than to the object. On NeRF Synthetic, we also use the alpha masks. Pixels with alpha below 0.5 contribute no surface points and instead provide free-space evidence along the whole ray. All methods in our NeRF Synthetic comparisons use these masks. NeuS uses them in its mask loss, and the others use them to composite the training images onto a background color.

\paragraph{Watertight mesh.} We choose the foreground reconstruction cube differently for each dataset. Skoltech3D supplies the cube's bounds, and on NeRF Synthetic we use $[-1.5,1.5]^3$ in Blender units. On DTU the cube encloses the unit sphere in the benchmark's normalized coordinates. On TnT we follow Neuralangelo~\cite{li2023neuralangelo} and compute the reference scan's bounding sphere, whose center and radius set the cube's center and half-width.

The retained depths give us oriented points for screened Poisson reconstruction~\cite{kazhdan2006poisson,kazhdan2013screened}. We exclude points at relative depth jumps of 2\% or more so normals do not cross silhouettes. We also use the depths to carve free space in a $256^3$ grid. For a retained depth $D$, a view votes for free space in front of $D-m$ and casts a behind-surface vote beyond $D+m$, as in Eq.~\eqref{eq:votes} of the main paper. The margin $m$ of 1\% of the cube width allows for depth error near the surface.

We extend these base votes in two ways. A rejected depth can still indicate empty space in front of it, so we let it cast free-space votes up to $0.99D-m$. Open sky needs different handling because its rays see no surface at all. DA3-Giant has no sky mask, but its confidence on open sky often reaches its minimum of 1.0. We therefore treat rejected pixels with confidence below 1.01 as background and let them vote for free space along the whole ray.

On the three object datasets, we carve a voxel by the base rule of Eq.~\eqref{eq:carve} in the main paper, which requires at least one free-space vote and at least as many free-space votes as behind-surface votes. On TnT, several views can see through the same pane of glass. To avoid carving it away, we also require at least ten free-space votes from retained depths or background rays. As a further exception on all four datasets, 25 background votes suffice to carve a voxel regardless of its behind-surface votes.

The boundary of the uncarved volume defines the Poisson envelope~\cite{kazhdan2020envelope}. We run enveloped Poisson reconstruction at octree depth 9 with 20 samples per node on the object datasets and at depth 10 with 55 on TnT. To preserve small observed parts, we remove components with fewer than 1,000 triangles only if the median distance from their vertices to the nearest depth sample exceeds 0.4\% of the cube width.

\paragraph{Neural fields.} At each point we interpolate two features at each of 16 hash-grid levels, with resolutions from 16 to about 2,048 per axis. A geometry MLP takes these features and predicts signed distance, 14 features for the color field, and an anisotropy parameter for the Objects as Volumes (OaV) opacity model~\cite{miller2024oav}. The color MLP predicts RGB from the distance, geometry features, position, normal, and viewing direction. Both MLPs have two 64-unit hidden layers with LeakyReLU activations.

Following Neuralangelo, we learn eight appearance parameters per TnT image to account for exposure differences between views. A separate field models the background outside the cube on DTU, on Skoltech3D, and on all TnT scenes except the indoor Meetingroom.

\paragraph{Pretraining.} We fit the SDF to the mesh for 1,000 Adam steps at a learning rate of $10^{-3}$ with all hash levels active. Each step uses $2^{18}$ points, half of which lie on the mesh. Another three eighths are surface points perturbed by logistic noise (standard deviation $8.5\times10^{-4}$ in the unit cube), and we sample the remaining eighth uniformly in $[0,1]^3$ to constrain the field away from the surface. For a target signed distance $d$, we divide the absolute SDF error by $|d|+0.01$, which gives more weight to points near the surface and keeps the loss finite on the mesh.

We then freeze the geometry for 2,000 steps and fit foreground color on pixels sampled uniformly from the training images. The color field thus fits the observations before image gradients can move the surface.

\paragraph{Ray sampling.} We build a $256^3$ occupancy grid from the current SDF to skip empty space along each ray. We keep cells with occupancy weight above $10^{-4}$ and place up to 64 coarse samples along the occupied segments. Hierarchical importance sampling then concentrates samples where they contribute most to the pixel. In each of two rounds, we estimate rendering weights from the samples so far and place 16 more according to those weights.

We sample training rays uniformly for the first 128 refinement steps to build an RGB error map for each image. We then choose views in proportion to their total error 90\% of the time and uniformly otherwise. Within each view we draw half the pixels from its error map and half uniformly to keep sampling low-error regions. We keep updating the maps during training, and the interval between updates grows by 10\% each time.

\paragraph{Joint refinement.} We unfreeze the geometry and optimize both fields with Adam at an initial learning rate of $3\times10^{-3}$. We multiply the rate by 0.33 every 10k optimizer updates starting at 40k on the object datasets, or every 20k starting at 160k on TnT. Only the coarsest 30\% of hash levels are active at first, so we blur the target colors by averaging them over a $17\times17$ pixel window. We then gradually open finer levels and reduce the window radius linearly to zero, following the schedules in Tab.~\ref{tab:supp_init_times}.

\begin{table}[t]
  \centering
  \footnotesize
  \setlength{\tabcolsep}{2.5pt}
  \begin{tabular*}{\linewidth}{@{}l@{\extracolsep{\fill}}rrr@{}}
    \toprule
     & Skoltech3D & NeRF Syn. & TnT \\
    \midrule
    Max.\ hash entries per level & $2^{20}$ & $2^{20}$ & $2^{22}$ \\
    All levels active (step) & 20k & 20k & 80k \\
    RGB blur ends (step) & 14k & 14k & 80k \\
    Inverse surface width: floor & $100\to3000$ & $100\to4000$ & $800\to4000$ \\
    Floor rises (steps) & 20k--30k & 20k--30k & 90k--150k \\
    Initial depth weight & 0.1 & 0.1 & 1.0 \\
    Refinement steps & 50k & 50k & 200k \\
    \midrule
    DA3 inference (s) & 6.8 & 8.5 & 18.3 \\
    Poisson mesh (s) & 10.9 & 7.3 & 24.4 \\
    SDF pretraining (s) & 5.4 & 3.6 & 10.1 \\
    RGB pretraining (s) & 36.1 & 16.5 & 25.6 \\
    \bottomrule
  \end{tabular*}
  \caption{\textbf{Field settings, refinement schedules, and initialization times.} Steps are counted from the start of joint refinement (k = 1,000). Times are means over 10 Skoltech3D objects, 8 NeRF Synthetic scenes, and 6 TnT scenes on one RTX~5090. RGB pretraining times include fitting the background where used.}
  \label{tab:supp_init_times}
\end{table}

\paragraph{Surface regularization and depth supervision.} We estimate SDF derivatives from four tetrahedral offsets around the query point. Each offset spans half a cell at the finest active hash level. The Eikonal weight stays at 0.1 throughout, whereas the curvature weight shrinks as finer levels open. We scale the base weight of $4\times10^{-4}$ by the active cell width relative to the coarsest level, which allows finer detail as training proceeds. To discourage spurious zero crossings, we add the penalty $10^{-4}\exp(-100|f|)$ to the objective in Eq.~\eqref{eq:loss} of the main paper and evaluate it at 1,024 uniformly sampled points per step.

In OaV's Gaussian model, the inverse surface width controls how sharply opacity changes near the surface. We learn it with a lower bound that rises exponentially over the interval in Tab.~\ref{tab:supp_init_times}. For depth supervision, we use only rays with foreground opacity above 0.01. The depth weight falls linearly to zero so the images can correct DA3's coarse depths. On DTU the weight falls only to half its initial value, which suppresses spurious surfaces in regions seen by few cameras. After refinement, we extract the final meshes for evaluation with marching cubes on a $2048^3$ grid.

\onecolumn
\section{Reconstructed Geometry}
\label{sec:supp_gallery}

Figure~\ref{fig:supp_gallery} compares \ours{} with PGSR, GW, and NeuS on each of the 24 scenes evaluated in the main paper and on the 15 DTU scans of Sec.~\ref{sec:supp_dtu}.

\medskip\noindent\begingroup\captionsetup{type=figure}\includegraphics[page=1,width=\linewidth]{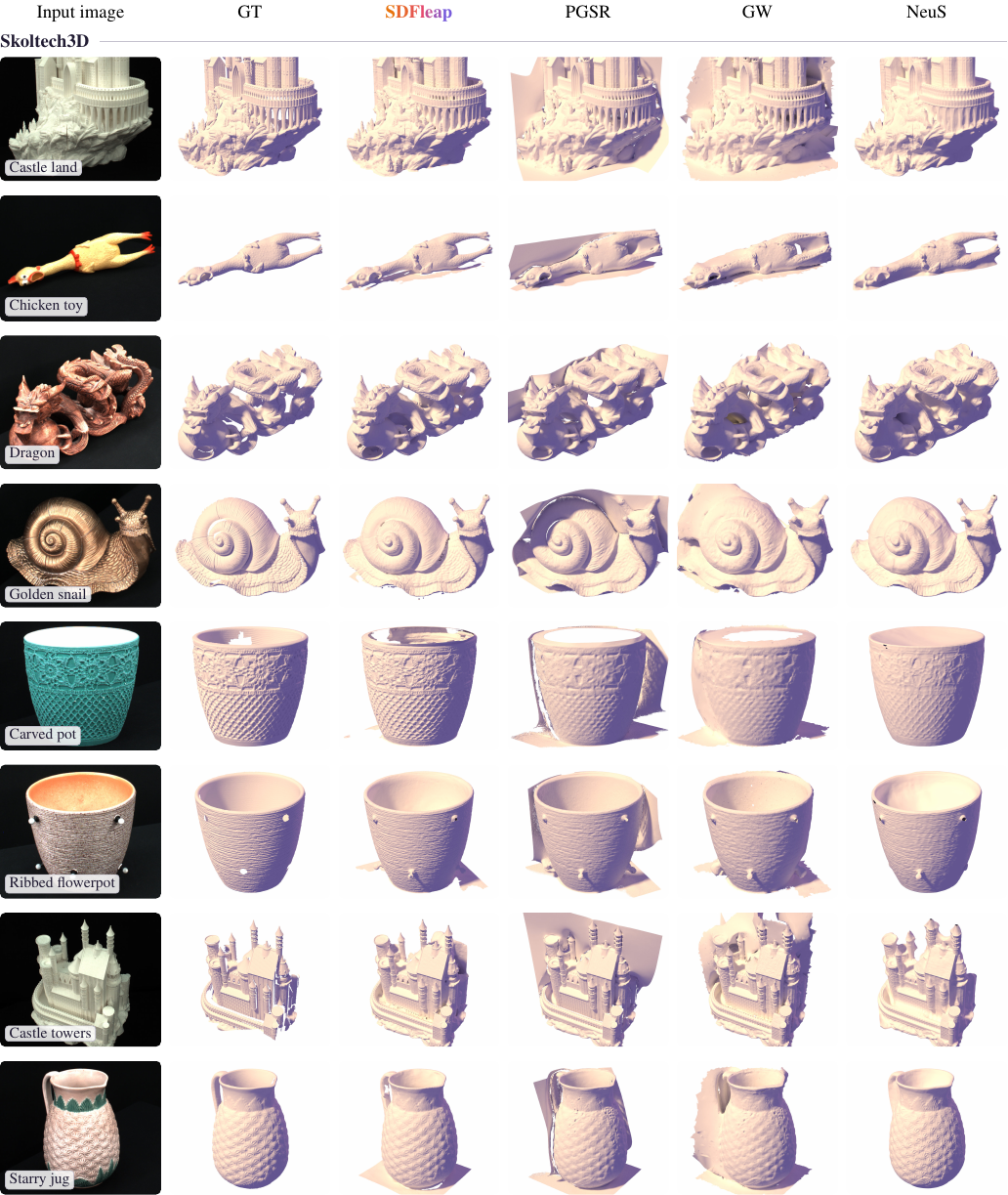}
\clearpage
\noindent\includegraphics[page=2,width=\linewidth]{fig/gallery.pdf}
\clearpage
\noindent\includegraphics[page=3,width=\linewidth]{fig/gallery.pdf}
\clearpage
\noindent\includegraphics[page=4,width=\linewidth]{fig/gallery.pdf}
\clearpage
\noindent\includegraphics[page=5,width=\linewidth]{fig/gallery.pdf}
\caption{\textbf{Reconstructed geometry.} Each row shows an input image, then the GT and the four reconstructions, all rendered from its camera. GT is the reference scan or Blender mesh. The last 15 rows show the DTU scans of Sec.~\ref{sec:supp_dtu}. On these scans, we show the mesh of \ours{} after its mask postprocessing and the other meshes as their methods output them. For display only, we trim \ours{} on Tanks\&Temples at the edges of its reconstruction cube and below the ground.}
\label{fig:supp_gallery}
\endgroup